\documentclass[runningheads,orivec]{llncs}
\usepackage[T1]{fontenc}
\usepackage{newtxtext}
\usepackage{amsmath}
\usepackage[varvw]{newtxmath}
\usepackage{graphicx}
\usepackage{xcolor}
\usepackage{booktabs,array,multirow}
\usepackage{microtype}
\usepackage{placeins}
\usepackage[hidelinks]{hyperref}
\hypersetup{
    pdftitle={Do Words Outweigh Visual Evidence? Probing Inside Pathology VLMs},
    pdfauthor={Gexin Huang, Myeongkyun Kang, Beidi Zhao, Zu-hua Gao, Xiaoxiao Li}
}
\begin{document}
\title{Do Words Outweigh Visual Evidence?\texorpdfstring{\\}{ }Probing Inside Pathology VLMs}
\titlerunning{Probing Inside Pathology VLMs}
\author{
    Gexin~Huang\inst{1,2} \and
    Myeongkyun~Kang\inst{1,2} \and
    Beidi~Zhao\inst{1,2} \and\newline
    Zu-hua~Gao\inst{1,3} \and
    Xiaoxiao~Li\inst{1,2,\#}
}
\authorrunning{G. Huang et al.}
\institute{
    University of British Columbia, Vancouver, BC, Canada \and
    Vector Institute, Toronto, ON, Canada \and
    BC Cancer Agency, Vancouver, BC, Canada\\[3pt]
    \textsuperscript{\#}Corresponding author.
}
\maketitle
\begin{abstract}
Interpreting histopathology requires recognizing fine-grained cellular morphology and tissue architecture. Yet pathology vision-language models (VLMs) can answer many diagnostic questions from text alone, making aggregate accuracy an unreliable measure of visual grounding. To understand how visual evidence interacts with language priors, we introduce a three-stage probing framework combining paired behavioral decomposition, internal vocabulary readout (MC-Lens), and visual intervention. We evaluate five pathology and medical VLMs on 1,920 multiple-choice questions.
First, language priors heavily dominate model behavior: adding the image leaves 62.6--76.4\% of predictions unchanged, and every model is far more likely to stick with a wrong text-only guess than to fix it (50.6--74.2\% vs.\ 9.4--34.4\%).
Second, internal probing explains this persistence through representational inertia: even after seeing the image, decoder layers continue to activate words tied to the model's text-only guess at the exact same depth (81.7--95.7\% of cases), showing that visual input rarely displaces early textual preferences.
Third, even when the image does fix a text-only mistake, that correction is fragile: blurring fine cellular detail causes the model to lose the fix and snap back to its exact original wrong guess in 69.0--90.5\% of disrupted cases.
These findings suggest that visual detail can temporarily suppress a competing language prior. Evaluation of pathology VLMs should therefore track visual error correction and its resilience to detail loss.

\keywords{Computational pathology \and Vision-language models \and Mechanistic interpretability \and Visual evidence \and Language shortcuts.}
\end{abstract}

\section{Introduction}
\label{sec:intro}

Pathologists distinguish cell types by nuclear morphology and interpret tissue architecture by examining how cells organize into glands, sheets, or nests. Because a description that fits one microscopic field may be invalid for an adjacent region, the clinical value of pathology vision-language models (VLMs)~\cite{quiltllava2024,pathchat2024,pathor12026} hinges on whether their predictions are grounded in the specific visual field under examination. In multiple-choice pathology question answering, however, the wording of the prompt alone often suggests a plausible answer. For instance, a named diagnosis may imply a stereotypical nuclear shape. A VLM that exploits such cues without inspecting the tissue takes a \emph{language shortcut}. It may answer familiar questions correctly yet miss atypical or conflicting visual patterns.

Recent studies have shown that pathology VLMs retain substantial accuracy even when images are omitted or severely degraded~\cite{pathvlmeval2025,pathbind2026}, and that minor prompt rephrasing can alter individual predictions despite stable overall scores~\cite{fourprobes2026}. These observations have motivated efforts to filter text-solvable questions~\cite{cleanslide2026}, trace visual attribution~\cite{pathsleuth2026}, and enforce region-level grounding~\cite{pathovera2026}. Aggregate scores alone cannot reveal whether a particular text-only preference survives the addition of an image. We still lack a systematic, instance-level account of \emph{how} language shortcuts operate when the image is present. Specifically, when a VLM views a pathology patch, how persistently do text-only preferences shape its internal representations and final predictions? Individual errors offer a revealing test. How often does a model repeat a text-only mistake despite seeing the tissue? When the image corrects that mistake, how firmly does the correction hold?

\begin{figure}[t]
\centering
\includegraphics[width=\linewidth]{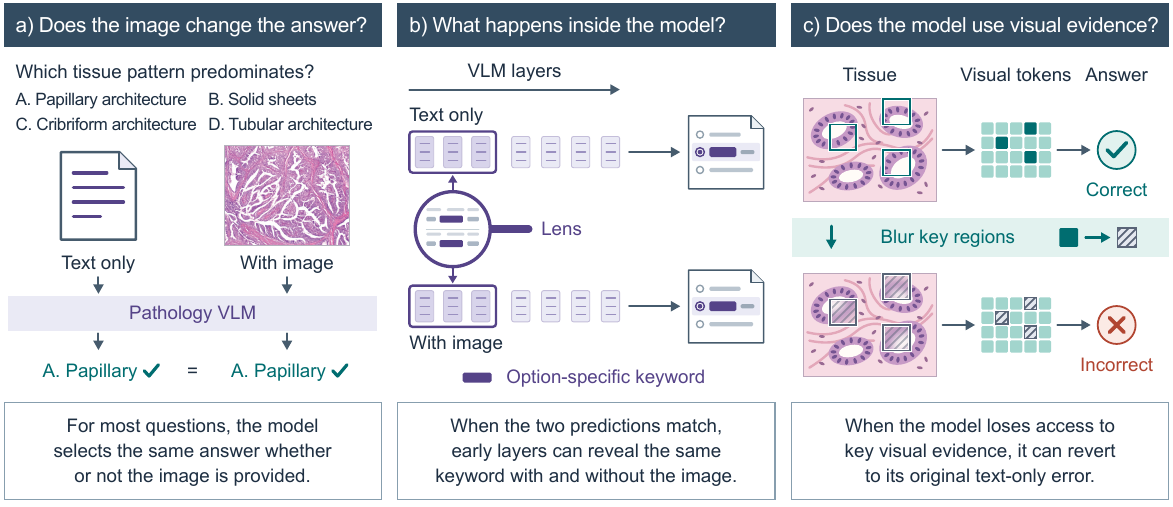}
\caption{Overview of our three-stage probing framework. (a) \textbf{Behavioral decomposition.} Models frequently select the same answer with and without the image. (b) \textbf{Internal readout.} MC-Lens~\cite{mclens2026} tracks option-specific tokens that recur at identical layers across runs before generation. (c) \textbf{Causal visual intervention.} Hatching illustrates how the loss of tissue detail can trigger the same error the model made without the image. The comparison across all five models replaces all visual tokens with those from the blurred patch.}
\label{fig:overview}
\end{figure}

To answer these questions, we propose a three-stage probing framework and apply it to five pathology and medical VLMs across 1,920 morphology-focused multiple-choice questions (Fig.~\ref{fig:overview}). First, we decompose paired text-only and image-plus-text predictions to separate unchanged choices from visual corrections and newly introduced errors. Second, we use MC-Lens~\cite{mclens2026} to project intermediate decoder states into vocabulary space prior to generation, tracking whether tokens specific to competing options persist across layers with and without the image. Third, we perform a causal visual intervention by replacing all visual tokens with those encoded from a Gaussian-blurred version of the same patch. This intervention weakens fine cellular detail while preserving the visual token layout. We test whether the model then returns to its original text-only error.

Our empirical investigation yields three main findings.
\begin{enumerate}
    \item \textbf{Text-only accuracy is well above chance, and most predictions persist when the image is added.} Accuracy without the image reaches 30.8--39.9\% versus 24.3--24.4\% for random guessing. Both runs yield the same answer on 62.6--76.4\% of questions.
    \item \textbf{Tokens specific to the chosen option often appear early and recur at the same layer when predictions match.} Before generation, MC-Lens detects these tokens on 44.1--64.7\% of questions without the image and 47.1--59.6\% with it. When both runs select the same option and yield a match, roughly three quarters of first matches occur in the first half of the decoder. Among unchanged choices with a text-only match, at least one identical token reappears at the same layer with the image in 81.7--95.7\% of cases.
    \item \textbf{Losing fine tissue detail can trigger the same mistake the image initially corrected.} Blurring changes the answer more frequently when the original image corrected an error than when the model answered correctly with and without the image. Of the corrections lost to blurring, 69.0--90.5\% revert to the exact wrong option chosen without the image.
\end{enumerate}

Together, these results suggest that pathology VLMs use fine-grained visual detail yet retain a competing language prior that can resurface when visual evidence weakens. Our framework provides two diagnostic metrics, the error correction rate and the blur-reversion rate, to guide the evaluation and mitigation of language shortcuts.

\section{Related Work}
\label{sec:related}

\noindent\textbf{Language Shortcuts in Pathology VLMs.}
Contrastive models such as PLIP and CONCH align histopathology images with language for retrieval and transfer~\cite{plip2023,conch2024}, while generative models including Quilt-LLaVA, PathChat, and Patho-R1 extend this capability to diagnostic dialogue~\cite{quiltllava2024,pathchat2024,pathor12026}. Benchmarks such as PathMMU and PathOPEN evaluate both visual interpretation and pathology knowledge~\cite{pathmmu2024,pathopen2026}. PathBind reports substantial text-only accuracy and weak visual localization~\cite{pathbind2026}. PathVLM-Eval finds that models can still answer questions with blurred or blacked-out images~\cite{pathvlmeval2025}. We decompose paired predictions at the instance level to quantify how often models repeat text-only mistakes and how often visual input corrects them.

\noindent\textbf{Mechanistic Probing of Medical VLMs.}
Sparse autoencoders have been used to uncover biological concepts in pathology encoders~\cite{plutosae2024,pathdissect2026} and to steer medical report generation~\cite{universalboosts2026}. MedProb demonstrates that linear probes can recover correct medical answers even when generation fails~\cite{medprob2026}. Vocabulary projection methods such as Tuned Lens~\cite{tunedlens2023} and MC-Lens~\cite{mclens2026} map intermediate decoder states into the output token space. We apply MC-Lens to track whether tokens distinguishing competing options recur at identical layers across text-only and image-plus-text runs, directly measuring representational inertia.

\noindent\textbf{Causal Interventions on Visual Evidence.}
CRAFT examines how textual context overrides visual evidence in medical VLMs~\cite{craft2026}, MedFocus assesses visual attribution by perturbing anatomical regions~\cite{medfocus2026}, and activation patching measures prediction shifts under internal state replacement~\cite{patchingbest2024}. We replace visual tokens with embeddings from a blurred patch to test whether weakening fine morphological detail causes the model to repeat a text-only error that the original image corrected.

\section{Probing Framework}
\label{sec:framework}

We formalize a three-stage framework to evaluate how visual evidence interacts with language priors in pathology VLMs. We present each model with the same question and options twice. In the \emph{Text only} condition, the model receives the prompt alone. In the \emph{With image} condition, the same prompt accompanies the pathology patch.

\subsection{Paired Behavioral Decomposition}
\label{sec:framework_behavior}

Aggregate accuracy gains can obscure whether visual input resolves errors or preserves text-only guesses. We therefore distinguish \emph{agreement} (whether the model selects the same option in both runs) from \emph{correctness} (whether each selection is correct). We use both criteria to assign each answer pair to one of five groups (Fig.~\ref{fig:outcomes}a).
\textbf{1)~Both-Correct} means the model selects the correct option in both runs.
\textbf{2)~Repeat-Error} means it selects the same incorrect option twice.
\textbf{3)~Image-Fixed} denotes a text-only error that the image corrects.
\textbf{4)~Image-Broken} denotes a correct text-only answer that becomes incorrect with the image.
\textbf{5)~Diff-Error} covers pairs in which the model selects two different incorrect options.

We use these groups to measure answer agreement, changes in accuracy, and how often text-only errors are repeated or corrected. Let $n_{\text{BC}}, n_{\text{RE}}, n_{\text{IF}}, n_{\text{IB}}, n_{\text{DE}}$ denote the numbers of answer pairs in their respective groups and $N$ the total number of answer pairs. The agreement rate is $(n_{\text{BC}}+n_{\text{RE}})/N$, and the net gain in accuracy is $(n_{\text{IF}}-n_{\text{IB}})/N$. To compare how often the model repeats and corrects an error, we use all $N_{\text{err}}=n_{\text{RE}}+n_{\text{IF}}+n_{\text{DE}}$ text-only errors as the denominator. The \emph{error repetition rate} is $n_{\text{RE}}/N_{\text{err}}$ and the \emph{error correction rate} is $n_{\text{IF}}/N_{\text{err}}$. Chance accuracy is the mean of $1/K_i$ over questions with $K_i$ options.

\subsection{Internal Readout via MC-Lens}
\label{sec:framework_mclens}

To inspect internal preferences prior to answer generation, we probe the final prompt position using MC-Lens~\cite{mclens2026}. Let $h_l$ denote the decoder hidden state at the final prompt position after layer $l$. A calibrated linear map $\bar{J}_l$ projects $h_l$ into the final hidden space, where the model's final normalization and unembedding matrix $W_{\text{out}}$ yield the vocabulary logits
\begin{equation}
    r_l = W_{\text{out}}\,\mathrm{Norm}(\bar{J}_l h_l).
    \label{eq:mclens}
\end{equation}
Following MC-Lens, we estimate $\bar{J}_l$ once per layer and model on a held-out calibration set. For each calibration example, we sum the pre-normalization final hidden states across question, option, and reference answer positions, compute the Jacobian with respect to the hidden state at each token position in layer $l$, average equally across image, text, and template token groups (excluding the first 16 and final positions), and average over calibration examples. We apply the same $\bar{J}_l$ to the text-only and image runs.

\noindent\textbf{Option-Specific Token Matching.}
Because an option letter only identifies a choice by position, we construct a separate option token set (lexicon) $S_{ij}$ of token IDs for each option $j$ of question $i$ ($S_{ij} \cap S_{ik} = \emptyset$ for $j \neq k$) before inspecting any predictions. We match tokens to (i) \emph{whole words} unique to one option (case-insensitive, taking precedence over fragments), (ii) \emph{related words} (inflections and predefined medical word families), and (iii) distinctive \emph{word fragments} (roots and subword pieces). If no whole word matches, we check related words and fragments jointly and discard tokens that identify multiple options. The text-only and image runs use the same sets. Modifiers and function words are retained whenever they distinguish alternatives (e.g., \emph{mild} vs.\ \emph{severe} atypia).

At each layer, we retain the top 50 lexical tokens containing an ASCII letter after excluding special tokens and markup. Standalone option letters (e.g., A or B) retain their positions in the ranking but do not count as matches. We set $M_{ij} = 1$ if any retained token belongs to $S_{ij}$ at any layer, and $0$ otherwise. For a model selecting option $c_i$ among $K_i$ choices, the two scores are
\begin{equation}
    \text{Chosen}_i = M_{i c_i}, \qquad \text{Others}_i = \frac{1}{K_i - 1}\sum_{j \neq c_i} M_{ij}.
    \label{eq:match_gap}
\end{equation}
We report $\text{Gap} = \text{Chosen} - \text{Others}$ in percentage points, giving each question equal weight. Each run uses its own choice.

\noindent\textbf{Depth Stages and Same-Layer Recurrence.}
We partition each decoder into four stages by relative depth (\emph{Shallow}, \emph{Middle}, \emph{Late}, \emph{Final}). To report the gap by depth, we compute $\text{Gap}$ separately at each layer using only matches from that layer, then average these values within each stage. For unchanged choices (\textbf{Both-Correct} and \textbf{Repeat-Error}), we measure whether the first option match occurs in the same stage in the two runs, restricting this comparison to questions with a match in both. Starting from all questions in each group with a text-only match, we define \emph{same-token, same-layer recurrence} as the fraction of questions where at least one matching token ID from the text-only run reappears at the exact same layer when the image is added.

\subsection{Causal Intervention via Visual Blurring}
\label{sec:framework_blur}

Internal token recurrence alone does not establish whether fine visual detail supports the final decision. To test the contribution of fine cellular and architectural detail, we apply a Gaussian blur (radius 20 pixels) to the input patch, preserve its padding, encode the blurred patch with the same vision encoder, and replace all visual embeddings at the decoder input while keeping text tokens, positional indices, and attention masks fixed. This intervention attenuates fine morphological detail while retaining coarse color patterns and the layout of visual tokens.

Let $z(j)$ denote the logit of option letter $j$ at answer onset. For any question answered correctly with the original image (\textbf{Both-Correct} or \textbf{Image-Fixed}), let $y$ be the correct option letter and $b$ the letter of the competing (incorrect) option with the highest logit under the original image. We measure the change in the correct option's lead over $b$ using the \emph{margin drop}
\begin{equation}
    d = \big[z_{\text{original}}(y) - z_{\text{original}}(b)\big] - \big[z_{\text{blurred}}(y) - z_{\text{blurred}}(b)\big].
    \label{eq:margin_drop}
\end{equation}
A positive $d$ indicates that blurring reduces the correct option's lead over $b$. We further re-rank all option letters after blurring to compute the \emph{switch rate} (whether a different option leads). For \textbf{Image-Fixed} questions, we define the \emph{blur-reversion rate} as the proportion of switches that return specifically to the model's original text-only error. To rule out a runner-up effect, we also check whether this error regains first place among switches where it ranked third or lower under the original image.

\section{Experimental Setup}
\label{sec:setup}

\subsection{Models and Evaluation Data}
\label{sec:setup_data}

We evaluate two pathology-specific VLMs, Patho-R1-7B~\cite{pathor12026} and Quilt-LLaVA-7B~\cite{quiltllava2024}, and three medical VLMs, HuatuoGPT-Vision-7B~\cite{huatuovision2024}, MedGemma-4B~\cite{medgemma2025}, and LLaVA-Med v1.5 (Mistral-7B)~\cite{llavamed2023}. We freeze all five models and calibrate MC-Lens separately for each on the same 139 morphology-focused questions from the PathMMU validation split~\cite{pathmmu2024}.

We apply two selection criteria to construct the evaluation set. \textbf{1)~Visual evidence.} Answering the question must require identifying a feature in the patch or drawing an inference from it, without additional clinical history or laboratory tests. \textbf{2)~Distinctive keywords.} Each option must contain at least one non-negated keyword absent from all other options for that question. Additionally, we retain one question per image, which we verify by pixel hash that the test images are unique and that none appears in the calibration set. The resulting set of 1,920 questions comprises 788 from PathMMU test-tiny~\cite{pathmmu2024}, 1,046 from PathBind~\cite{pathbind2026}, and 86 from PathOPEN~\cite{pathopen2026}. Of the PathBind questions, 1,011 originate from the full PathMMU test split. Their images are disjoint from our test-tiny subset.

\subsection{Implementation and Statistical Protocol}
\label{sec:setup_protocol}

We preserve the aspect ratio of each patch on a $336\times336$ canvas before applying each model's image processor. Each patch yields 144 visual tokens in Patho-R1 and HuatuoGPT-Vision, 256 in MedGemma, and 576 in Quilt-LLaVA and LLaVA-Med.

Both prompts present the question followed by the lettered options, one per line in the original order. We end the user message with the instruction ``Return the selected option letter and its text. Do not include an explanation.'' In the \emph{With image} condition, the patch precedes the question. We use each model's chat template, probe the final prompt token before generation, and allow up to 512 generated tokens.

LLaVA-Med does not consistently follow the requested answer format. We therefore prefill its response with \mbox{\texttt{The correct option is :}} and probe the colon in both runs. We exclude 32 questions for which at least one of the two responses fails to identify a single valid option. This yields 9,568 valid pairs, with 1,888 for LLaVA-Med and 1,920 for each of the other four models.

We estimate 95\% confidence intervals with 5,000 bootstrap resamples. For match gaps, we resample questions within datasets, keeping both inputs, all layers, and all options together. Because \textbf{Image-Fixed} answers may start with smaller logit margins than \textbf{Both-Correct} answers, we compare switch rates within strata defined by dataset, option count, and original margin in bins of one logit. We weight each shared stratum by $n_{\text{BC}} n_{\text{IF}}/(n_{\text{BC}}+n_{\text{IF}})$ and resample within each group and stratum.

\section{Empirical Findings}
\label{sec:results}
\setlength{\textfloatsep}{10pt plus 5pt minus 2pt}
\setlength{\floatsep}{7pt plus 2pt minus 1pt}

\subsection{Text-Only Accuracy and the Effect of Adding the Image}
\label{sec:res_behavior}

\begin{figure}[t]
\centering
\includegraphics[width=\linewidth]{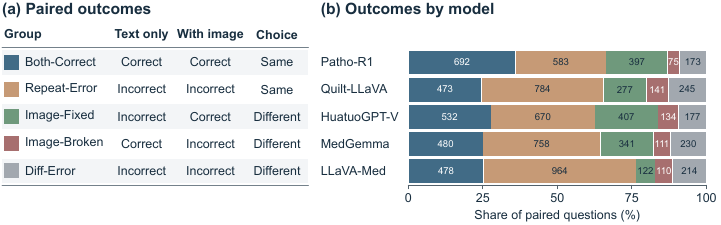}
\caption{\textbf{Paired outcomes.} (a) Each pair belongs to one group. (b) Segment widths show shares of all parsed pairs (1,920 per model, 1,888 for LLaVA-Med). Labels give counts.}
\label{fig:outcomes}
\end{figure}

We compare text-only accuracy with chance and track each model's choices with and without the image (Table~\ref{tab:accuracy_outcomes} and Fig.~\ref{fig:outcomes}). Images improve accuracy by 0.6 to 16.8 percentage points, yet 45.7--66.9\% of unchanged answers are wrong. Of all text-only errors, models repeat 50.6--74.2\% and correct 9.4--34.4\% when given the image. Repetition exceeds correction in all 15 model and dataset combinations. Patho-R1 gains the most (+16.8 points), yet repeats 583 of its 1,153 text-only errors and corrects 397.

\begin{table}[t]
\centering
\caption{Accuracy and paired outcomes. (a) Gain is the change in overall accuracy in percentage points after adding the image, computed before rounding. (b) Agreement is the percentage of questions with the same choice in both runs. The last two columns show how often the model repeats or corrects a text-only error. Their denominator includes all text-only errors, even those that change to a different wrong answer.}
\label{tab:accuracy_outcomes}
\fontsize{8}{9}\selectfont
\newcommand{\pairedhead}[1]{\begin{tabular}[b]{@{}c@{}}#1\end{tabular}}
\setlength{\heavyrulewidth}{0.55pt}
\setlength{\lightrulewidth}{0.35pt}
\setlength{\cmidrulewidth}{0.30pt}
\setlength{\tabcolsep}{0pt}\renewcommand{\arraystretch}{1.00}
\begin{tabular*}{\linewidth}{@{\extracolsep{\fill}}llccccc@{}}
\toprule
(a) Accuracy & & \multicolumn{4}{c}{Correct answers (\%)} & \\
\cmidrule(lr){3-6}
Model & Input & PathMMU~\cite{pathmmu2024} & PathBind~\cite{pathbind2026} & PathOPEN~\cite{pathopen2026} & Overall & Gain \\
\midrule
\multirow{2}{*}{Patho-R1~\cite{pathor12026}} & Text only & 46.3 & 34.2 & 51.2 & 39.9 & \multirow{2}{*}{$+16.8$} \\
 & With image & 62.3 & 52.7 & 54.7 & 56.7 &  \\
\addlinespace[1pt]
\multirow{2}{*}{Quilt-LLaVA~\cite{quiltllava2024}} & Text only & 32.6 & 30.2 & 47.7 & 32.0 & \multirow{2}{*}{$+7.1$} \\
 & With image & 42.6 & 35.4 & 51.2 & 39.1 &  \\
\addlinespace[1pt]
\multirow{2}{*}{HuatuoGPT-V~\cite{huatuovision2024}} & Text only & 40.2 & 28.6 & 58.1 & 34.7 & \multirow{2}{*}{$+14.2$} \\
 & With image & 55.8 & 43.4 & 52.3 & 48.9 &  \\
\addlinespace[1pt]
\multirow{2}{*}{MedGemma~\cite{medgemma2025}} & Text only & 35.7 & 25.5 & 50.0 & 30.8 & \multirow{2}{*}{$+12.0$} \\
 & With image & 48.4 & 37.7 & 53.5 & 42.8 &  \\
\addlinespace[1pt]
\multirow{2}{*}{LLaVA-Med~\cite{llavamed2023}} & Text only & 27.2 & 33.5 & 38.6 & 31.1 & \multirow{2}{*}{$+0.6$} \\
 & With image & 27.8 & 34.6 & 33.7 & 31.8 &  \\
\end{tabular*}\par\smallskip
\begin{tabular*}{\linewidth}{@{\extracolsep{\fill}}l*{9}{c}@{}}
\toprule
(b) Rates (\%) & \multicolumn{2}{c}{All pairs} & \multicolumn{2}{c}{Same choice} & \multicolumn{3}{c}{Changed choice} & \multicolumn{2}{c}{Text-only errors} \\
\cmidrule(lr){2-3}\cmidrule(lr){4-5}\cmidrule(lr){6-8}\cmidrule(lr){9-10}
Model & Chance & Agreement & \pairedhead{Both-\\Correct} & \pairedhead{Repeat-\\Error} & \pairedhead{Image-\\Fixed} & \pairedhead{Image-\\Broken} & \pairedhead{Diff-\\Error} & \pairedhead{Repeat-\\Error} & \pairedhead{Image-\\Fixed} \\
\midrule
Patho-R1 & 24.4 & 66.4 & 54.3 & 45.7 & 61.6 & 11.6 & 26.8 & 50.6 & 34.4 \\
Quilt-LLaVA & 24.4 & 65.5 & 37.6 & 62.4 & 41.8 & 21.3 & 37.0 & 60.0 & 21.2 \\
HuatuoGPT-V & 24.4 & 62.6 & 44.3 & 55.7 & 56.7 & 18.7 & 24.7 & 53.4 & 32.5 \\
MedGemma & 24.4 & 64.5 & 38.8 & 61.2 & 50.0 & 16.3 & 33.7 & 57.0 & 25.7 \\
LLaVA-Med & 24.3 & 76.4 & 33.1 & 66.9 & 27.4 & 24.7 & 48.0 & 74.2 & 9.4 \\
\bottomrule
\end{tabular*}
\end{table}

\noindent\textbf{Finding 1: Models score well above chance on text alone, and adding the image leaves most predictions unchanged.} Across the five models, text-only accuracy reaches 30.8--39.9\%, compared with 24.3--24.4\% for random guessing. The models choose the same option with and without the image on 62.6--76.4\% of questions.

\subsection{Early Readout and Same-Layer Recurrence of Option-Specific Tokens}
\label{sec:res_mclens}

\begin{figure}[t]
\centering
\includegraphics[width=\linewidth]{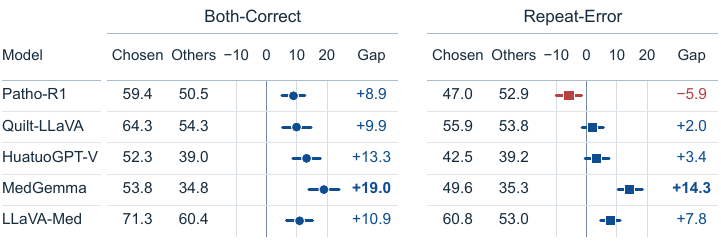}
\caption{Text-only MC-Lens matches when the model selects the same option with and without the image. Chosen gives the match rate (\%) for the selected option. Others gives the mean rate for the alternatives. Points show Chosen minus Others in percentage points, computed before rounding. Lines show 95\% bootstrap confidence intervals. Blue indicates a positive gap and red a negative gap. Bold marks the largest estimate in each group.}
\label{fig:mclens_gap}
\end{figure}

Since most choices persist with the image, we ask whether MC-Lens can detect tokens unique to the eventual choice before generation (Table~\ref{tab:mclens_gap}). Every option appears in the prompt, so we compare the chosen option with the alternatives (Fig.~\ref{fig:mclens_gap}). Without the image, the chosen option leads by 3.2 to 14.6 percentage points overall and 8.9 to 19.0 points on \textbf{Both-Correct} questions. The latter gap persists when every option has a matchable token (9.1 to 17.7 points) or alternatives have as many distinctive words as the chosen option (6.0 to 12.2 points). On \textbf{Repeat-Error} questions, the gap ranges from $-5.9$ points in Patho-R1 to $+14.3$ in MedGemma.

\begin{table}[t]
\centering
\caption{MC-Lens matches at any decoder layer. \emph{Chosen} is the percentage of questions with a match to the selected option. \emph{Others} is the mean percentage of alternatives matched per question. \emph{Gap} is Chosen minus Others in percentage points before rounding. Darker blue indicates a larger gap. \emph{Same choice} pools Both-Correct and Repeat-Error.}
\label{tab:mclens_gap}
\fontsize{8}{10}\selectfont
\setlength{\heavyrulewidth}{0.55pt}
\setlength{\lightrulewidth}{0.35pt}
\setlength{\cmidrulewidth}{0.30pt}
\setlength{\tabcolsep}{0pt}\renewcommand{\arraystretch}{1.03}
\setlength{\fboxsep}{0pt}
\newcommand{\gapcell}[2]{\colorbox[HTML]{#1}{\makebox[30pt][c]{\rule[-2.4pt]{0pt}{9.9pt}#2}}}
\begin{tabular*}{\linewidth}{@{\extracolsep{\fill}}ll*{6}{c}@{}}
\toprule
& & \multicolumn{3}{c}{All pairs} & \multicolumn{3}{c}{Same choice} \\
\cmidrule(lr){3-5}\cmidrule(lr){6-8}
Model & Input & Chosen & Others & Gap & Chosen & Others & Gap \\
\midrule
\multirow{2}{*}{Patho-R1~\cite{pathor12026}} & Text only & 52.6 & 49.4 & \gapcell{DFE7F0}{+3.2} & 53.7 & 51.6 & \gapcell{E3EAF2}{+2.2} \\
 & With image & 48.6 & 48.0 & \gapcell{EAF0F6}{+0.6} & 50.0 & 49.9 & \gapcell{EDF1F7}{+0.1} \\
\addlinespace[2pt]
\multirow{2}{*}{Quilt-LLaVA~\cite{quiltllava2024}} & Text only & 58.6 & 53.8 & \gapcell{D8E2ED}{+4.8} & 59.0 & 54.0 & \gapcell{D7E1ED}{+5.0} \\
 & With image & 59.6 & 55.9 & \gapcell{DCE5EF}{+3.8} & 60.6 & 56.3 & \gapcell{DAE4EE}{+4.3} \\
\addlinespace[2pt]
\multirow{2}{*}{HuatuoGPT-V~\cite{huatuovision2024}} & Text only & 44.1 & 37.1 & \gapcell{CEDBE9}{+7.0} & 46.8 & 39.1 & \gapcell{CBD8E7}{+7.7} \\
 & With image & 47.1 & 39.4 & \gapcell{CBD8E7}{+7.7} & 49.3 & 41.7 & \gapcell{CBD9E8}{+7.6} \\
\addlinespace[2pt]
\multirow{2}{*}{MedGemma~\cite{medgemma2025}} & Text only & 49.5 & 34.9 & \gapcell{ADC2DA}{+14.6} & 51.2 & 35.1 & \gapcell{A6BDD7}{+16.1} \\
 & With image & 54.8 & 37.3 & \gapcell{9FB8D4}{+17.6} & 56.0 & 37.3 & \gapcell{9BB5D2}{+18.6} \\
\addlinespace[2pt]
\multirow{2}{*}{LLaVA-Med~\cite{llavamed2023}} & Text only & 64.7 & 56.8 & \gapcell{CAD7E7}{+8.0} & 64.3 & 55.4 & \gapcell{C6D5E5}{+8.8} \\
 & With image & 54.6 & 45.0 & \gapcell{C3D2E4}{+9.6} & 54.1 & 44.0 & \gapcell{C0D1E3}{+10.1} \\
\bottomrule
\end{tabular*}
\end{table}

To locate the first match, we pool the 3,221 pairs across all five models in which both runs select the same option and both yield a match (Table~\ref{tab:mclens_depth}). The first match occurs in the shallow layers alone on 56.0\% of text-only runs and 55.4\% of runs with the image. Including the middle layers raises these shares to 74.5\% and 73.0\%, respectively. We then track each matching token ID from the text-only run. At least one recurs at the same layer in 85.3--95.7\% of \textbf{Both-Correct} and 81.7--94.5\% of \textbf{Repeat-Error} cases with a text-only match (Table~\ref{tab:recurrence_blur}a).

\begin{table}[!t]
\centering
\caption{MC-Lens readouts by decoder depth. Shallow, Middle, Late and Final denote successive quarters of the decoder. \emph{First match} shows the distribution of the earliest match to the chosen option across quarters for questions with a match in both runs. Darker green indicates a larger share. \emph{Gap per layer} is the chosen option's match rate minus the mean for the alternatives, averaged across layers in each quarter for the full outcome group. Blue indicates a positive gap and orange a negative gap, in percentage points (pp).}
\label{tab:mclens_depth}
\fontsize{8}{10}\selectfont
\setlength{\heavyrulewidth}{0.55pt}
\setlength{\cmidrulewidth}{0.3pt}
\setlength{\tabcolsep}{0pt}
\setlength{\fboxsep}{0pt}
\renewcommand{\arraystretch}{1.29}
\edef\stagewidth{\the\dimexpr(\linewidth-62pt-42pt-7pt)/8\relax}
\newcommand{\depthcell}[2]{%
  \makebox[\stagewidth]{\colorbox[HTML]{#1}{%
    \makebox[\dimexpr\stagewidth-0.7pt\relax]{\rule[-3.47pt]{0pt}{12.18pt}#2}}}}
\newcommand{\depthlight}[2]{\depthcell{#1}{\textcolor{white}{#2}}}
\newcommand{\depthgroup}[3]{%
  \multicolumn{10}{@{}l@{}}{\colorbox[HTML]{#1}{\makebox[\linewidth][l]{%
    \rule[-4.3pt]{0pt}{14pt}\hspace{4pt}\textcolor[HTML]{#2}{#3}}}}}
\newcommand{\depthsep}{\noalign{\vskip 0.85pt{\color[HTML]{D9E2E8}\hrule height 0.35pt}\vskip 0.85pt}}
\begin{tabular}{@{}ll*{4}{c}@{\hspace{7pt}}*{4}{c}@{}}
\toprule
& & \multicolumn{4}{c@{\hspace{7pt}}}{First match (\%)} & \multicolumn{4}{c@{}}{Gap per layer (pp)} \\
\cmidrule(r{7pt}){3-6}\cmidrule{7-10}
\makebox[62pt][l]{Model} & \makebox[42pt][l]{Input}
& Shallow & Middle & Late & Final & Shallow & Middle & Late & Final \\
\addlinespace[1pt]
\depthgroup{E4F0F5}{236689}{Both-Correct} \\
\addlinespace[1.3pt]
\multirow{2}{*}{Patho-R1~\cite{pathor12026}} & Text only
    & \depthlight{317A6D}{70.7} & \depthcell{D0E5E0}{17.3} & \depthcell{EDF4F3}{2.9} & \depthcell{E0EEEB}{9.1}
    & \depthcell{DDE9F0}{1.7} & \depthcell{BFD6E4}{3.5} & \depthcell{DAE7EF}{1.8} & \depthcell{D6E4ED}{2.2} \\
 & With image
    & \depthlight{337C6F}{68.8} & \depthcell{CAE3DD}{20.3} & \depthcell{ECF4F2}{3.2} & \depthcell{E3EFED}{7.7}
    & \depthcell{E3EDF3}{1.3} & \depthcell{B8D1E1}{4.0} & \depthcell{DDE9F0}{1.7} & \depthcell{EDF3F6}{0.7} \\
\depthsep
\multirow{2}{*}{Quilt-LLaVA~\cite{quiltllava2024}} & Text only
    & \depthlight{3F877A}{63.8} & \depthcell{D2E7E2}{16.4} & \depthcell{DCECE8}{11.3} & \depthcell{E2EFEC}{8.5}
    & \depthcell{CFE0EA}{2.6} & \depthcell{CFE0EA}{2.5} & \depthcell{D6E4ED}{2.2} & \depthlight{3F85B0}{11.4} \\
 & With image
    & \depthlight{358073}{66.6} & \depthcell{D0E5E0}{17.4} & \depthcell{E1EEEB}{8.9} & \depthcell{E4F0ED}{7.2}
    & \depthcell{A8C7DA}{4.9} & \depthcell{ADCADC}{4.7} & \depthcell{D1E1EB}{2.4} & \depthlight{4488B2}{11.2} \\
\depthsep
\multirow{2}{*}{HuatuoGPT-V~\cite{huatuovision2024}} & Text only
    & \depthlight{1D5A4E}{90.4} & \depthcell{E4F0ED}{7.0} & \depthcell{EEF5F4}{2.2} & \depthcell{F2F7F6}{0.4}
    & \depthcell{91B9D1}{6.3} & \depthcell{ADCADC}{4.6} & \depthcell{EDF3F6}{0.7} & \depthcell{DFEAF1}{1.5} \\
 & With image
    & \depthlight{1A564B}{93.0} & \depthcell{E8F2F0}{5.2} & \depthcell{EFF5F4}{1.9} & \depthcell{F2F7F6}{0.0}
    & \depthcell{96BCD3}{6.0} & \depthcell{A6C6DA}{5.1} & \depthcell{EFF4F7}{0.6} & \depthcell{DFEAF1}{1.5} \\
\depthsep
\multirow{2}{*}{MedGemma~\cite{medgemma2025}} & Text only
    & \depthlight{458B7F}{62.3} & \depthcell{DDECE9}{10.9} & \depthcell{E2EFEC}{7.9} & \depthcell{CDE4DE}{18.8}
    & \depthcell{B4CFDF}{4.2} & \depthcell{E8F0F4}{1.0} & \depthcell{E6EEF4}{1.2} & \depthcell{A6C6DA}{5.1} \\
 & With image
    & \depthlight{42897C}{63.2} & \depthcell{DBEBE8}{11.7} & \depthcell{DDECE9}{10.9} & \depthcell{D6E9E4}{14.2}
    & \depthcell{A1C3D8}{5.3} & \depthcell{E3EDF3}{1.3} & \depthcell{CADDE8}{2.8} & \depthcell{A8C7DA}{5.0} \\
\depthsep
\multirow{2}{*}{LLaVA-Med~\cite{llavamed2023}} & Text only
    & \depthcell{D8EAE6}{13.3} & \depthcell{B2D6CD}{32.3} & \depthcell{ADD3CA}{34.4} & \depthcell{CAE3DD}{20.1}
    & \depthcell{F3F7F9}{0.3} & \depthcell{E3EDF3}{1.3} & \depthlight{367EAB}{12.1} & \depthlight{12486D}{23.8} \\
 & With image
    & \depthcell{E3EFED}{7.5} & \depthcell{B9D9D1}{29.3} & \depthcell{B9DAD2}{28.6} & \depthcell{ACD2C9}{34.7}
    & \depthcell{F3F7F9}{0.3} & \depthcell{F1F6F8}{0.4} & \depthcell{8FB7D0}{6.5} & \depthlight{23628B}{18.1} \\
\addlinespace[3pt]
\depthgroup{F9EFE5}{AD561E}{Repeat-Error} \\
\addlinespace[1.3pt]
\multirow{2}{*}{Patho-R1~\cite{pathor12026}} & Text only
    & \depthlight{368174}{66.2} & \depthcell{C5E0D9}{22.7} & \depthcell{EDF5F3}{2.7} & \depthcell{E2EFEC}{8.4}
    & \depthcell{CD8251}{$-4.6$} & \depthcell{EEDDD2}{$-1.1$} & \depthcell{F1F6F8}{0.5} & \depthcell{E1ECF2}{1.4} \\
 & With image
    & \depthlight{368174}{66.2} & \depthcell{C9E2DC}{20.9} & \depthcell{EDF4F3}{3.1} & \depthcell{DFEDEA}{9.8}
    & \depthcell{CF885A}{$-4.4$} & \depthcell{EFE0D6}{$-1.0$} & \depthcell{EDF3F6}{0.7} & \depthcell{F6F9FA}{0.2} \\
\depthsep
\multirow{2}{*}{Quilt-LLaVA~\cite{quiltllava2024}} & Text only
    & \depthlight{337E71}{68.3} & \depthcell{DAEBE7}{12.2} & \depthcell{D9EAE6}{12.6} & \depthcell{E5F0EE}{6.9}
    & \depthcell{F8FAFB}{0.0} & \depthcell{F1F6F8}{0.4} & \depthcell{CFE0EA}{2.6} & \depthcell{88B3CD}{6.9} \\
 & With image
    & \depthlight{337C6F}{69.0} & \depthcell{DAEBE7}{12.4} & \depthcell{DBEBE7}{11.9} & \depthcell{E5F0EE}{6.7}
    & \depthcell{E6EEF4}{1.2} & \depthcell{F1F6F8}{0.5} & \depthcell{CADDE8}{2.8} & \depthcell{9DC0D6}{5.6} \\
\depthsep
\multirow{2}{*}{HuatuoGPT-V~\cite{huatuovision2024}} & Text only
    & \depthlight{206054}{87.1} & \depthcell{E2EFEC}{7.9} & \depthcell{EFF5F4}{1.8} & \depthcell{ECF4F2}{3.2}
    & \depthcell{D8E6EE}{2.0} & \depthcell{F6F9FA}{0.2} & \depthcell{F8FAFB}{0.0} & \depthcell{F1F6F8}{0.5} \\
 & With image
    & \depthlight{1F5E52}{88.1} & \depthcell{E2EFEC}{7.9} & \depthcell{EEF5F4}{2.2} & \depthcell{EFF5F4}{1.8}
    & \depthcell{D8E6EE}{2.0} & \depthcell{F6F9FA}{0.1} & \depthcell{F8FAFB}{0.0} & \depthcell{EFF4F7}{0.6} \\
\depthsep
\multirow{2}{*}{MedGemma~\cite{medgemma2025}} & Text only
    & \depthcell{6DA79C}{51.3} & \depthcell{D4E8E3}{15.2} & \depthcell{D8EAE6}{12.9} & \depthcell{CAE2DC}{20.6}
    & \depthcell{D1E1EB}{2.4} & \depthcell{D8E6EE}{2.0} & \depthcell{E6EEF4}{1.2} & \depthcell{BFD6E4}{3.6} \\
 & With image
    & \depthcell{609E92}{55.0} & \depthcell{D4E8E3}{15.2} & \depthcell{D6E9E4}{14.3} & \depthcell{D4E7E3}{15.5}
    & \depthcell{C1D7E5}{3.4} & \depthcell{D6E4ED}{2.2} & \depthcell{C8DCE7}{3.0} & \depthcell{B8D1E1}{3.9} \\
\depthsep
\multirow{2}{*}{LLaVA-Med~\cite{llavamed2023}} & Text only
    & \depthcell{D8EAE6}{13.2} & \depthcell{AAD1C8}{35.1} & \depthcell{B3D7CE}{31.7} & \depthcell{CAE3DD}{20.0}
    & \depthcell{F8FAFB}{0.0} & \depthcell{F6F9FA}{0.2} & \depthcell{6FA3C3}{8.5} & \depthlight{2D719B}{15.1} \\
 & With image
    & \depthcell{E5F0EE}{6.7} & \depthcell{B9D9D1}{29.0} & \depthcell{B5D8CF}{30.7} & \depthcell{AFD4CB}{33.6}
    & \depthcell{F8FAFB}{0.0} & \depthcell{F7F7F7}{$-0.1$} & \depthcell{BDD4E3}{3.7} & \depthlight{4488B2}{11.1} \\
\bottomrule
\end{tabular}
\end{table}

As a control, we pair each \textbf{Both-Correct} text-only readout with image-conditioned readouts from other questions in that group matched by model, dataset, and option count. Recurrence for the same question exceeds this baseline by 1.0--1.9 percentage points in shallow layers and by 1.3--52.7 points across all layers. Tokens for the chosen option recur 2.6--13.1 points more often than those for alternatives matched in the same text-only run.

\noindent\textbf{Finding 2: Option-specific tokens often appear early and recur at the same layer when predictions match.} MC-Lens detects tokens unique to the chosen option on 44.1--64.7\% of questions without the image and 47.1--59.6\% with it. For unchanged choices with matches in both runs, roughly three quarters of first matches occur in shallow or middle layers. When both runs select the same option and the text-only readout contains a match, at least one identical token recurs at the same layer in 81.7--95.7\% of cases.

\subsection{The Original Text-Only Error Can Recur When Visual Detail Is Lost}
\label{sec:res_blur}

Does same-layer token recurrence mean that visual input contributes nothing to unchanged choices? We intervene on all 4,199 correct responses with the original patch (\textbf{Both-Correct} and \textbf{Image-Fixed}) by replacing visual tokens with those from the same patch after Gaussian blurring (Table~\ref{tab:recurrence_blur}b).

\begin{table}[t]
\centering
\caption{Token recurrence and sensitivity to visual detail. (a) We compare the first matching stage across runs for questions with a chosen-option match in both. Among questions with a text-only match, we measure how often the same token recurs at the same layer with the image. (b) We replace all visual tokens with those from the blurred patch. The margin drop $d$ measures the decrease in the correct option's lead over the original runner-up. A switch changes the leading option. The final columns report returns to the original text-only error among all Image-Fixed cases and among those that switch.}
\label{tab:recurrence_blur}
\fontsize{8}{10}\selectfont
\newcommand{\pairedhead}[1]{\begin{tabular}[b]{@{}c@{}}#1\end{tabular}}
\setlength{\heavyrulewidth}{0.55pt}
\setlength{\lightrulewidth}{0.35pt}
\setlength{\cmidrulewidth}{0.30pt}
\setlength{\tabcolsep}{0pt}\renewcommand{\arraystretch}{1.05}
\begin{tabular*}{\linewidth}{@{\extracolsep{\fill}}lcccc@{}}
\toprule
(a) Original inputs & \multicolumn{2}{c}{First match in the same stage (\%)} & \multicolumn{2}{c}{Same token at the same layer (\%)} \\
\cmidrule(lr){2-3}\cmidrule(lr){4-5}
Model & Both-Correct & Repeat-Error & Both-Correct & Repeat-Error \\
\midrule
Patho-R1~\cite{pathor12026} & 92.5 & 92.4 & 90.5 & 81.8 \\
Quilt-LLaVA~\cite{quiltllava2024} & 90.1 & 87.8 & 94.7 & 94.5 \\
HuatuoGPT-V~\cite{huatuovision2024} & 96.3 & 91.4 & 95.7 & 93.0 \\
MedGemma~\cite{medgemma2025} & 90.8 & 86.8 & 91.5 & 91.0 \\
LLaVA-Med~\cite{llavamed2023} & 70.1 & 74.1 & 85.3 & 81.7 \\
\end{tabular*}\par\smallskip
\begin{tabular*}{\linewidth}{@{\extracolsep{\fill}}lcccccc@{}}
\toprule
(b) After blur & \multicolumn{2}{c}{Mean drop $d$ (logits)} & \multicolumn{2}{c}{Switches (\%)} & \multicolumn{2}{c}{Text-only error returns (\%)} \\
\cmidrule(lr){2-3}\cmidrule(lr){4-5}\cmidrule(lr){6-7}
Model & \pairedhead{Both-\\Correct} & \pairedhead{Image-\\Fixed} & \pairedhead{Both-\\Correct} & \pairedhead{Image-\\Fixed} & \pairedhead{All\\corrections} & \pairedhead{Lost\\corrections} \\
\midrule
Patho-R1~\cite{pathor12026} & $1.53$ & $3.79$ & 7.7 & 79.6 & 70.3 & 88.3 \\
Quilt-LLaVA~\cite{quiltllava2024} & $0.44$ & $1.49$ & 14.6 & 58.1 & 45.8 & 78.9 \\
HuatuoGPT-V~\cite{huatuovision2024} & $0.78$ & $1.44$ & 17.5 & 77.4 & 70.0 & 90.5 \\
MedGemma~\cite{medgemma2025} & $3.56$ & $8.90$ & 25.2 & 68.0 & 49.6 & 72.8 \\
LLaVA-Med~\cite{llavamed2023} & $-0.04$ & $0.23$ & 3.8 & 23.8 & 16.4 & 69.0 \\
\bottomrule
\end{tabular*}
\end{table}

For every model, blurring causes a larger mean margin drop $d$ and a higher switch rate in \textbf{Image-Fixed} than in \textbf{Both-Correct}. For example, mean margin drop increases from 1.53 to 3.79 logits in Patho-R1 and from 3.56 to 8.90 logits in MedGemma. The change is smaller in LLaVA-Med, from $-0.04$ to 0.23 logits. Switch rates rise from 7.7\% to 79.6\% in Patho-R1 and from 3.8\% to 23.8\% in LLaVA-Med. After stratifying by dataset, option count, and original logit margin, adjusted switch-rate differences remain large, ranging from 15.5 percentage points in LLaVA-Med (95\% CI 7.6--23.7) to 68.3 points in Patho-R1 (63.1--73.1). This asymmetry indicates that \textbf{Both-Correct} predictions are buffered by language priors and are therefore less sensitive to visual degradation, whereas \textbf{Image-Fixed} predictions rely heavily on fine tissue detail to override an incorrect textual prior. Still, visual detail reinforces some unchanged choices. Among \textbf{Both-Correct} cases exhibiting same-layer token recurrence, blurring narrows the winning margin without flipping the answer in 43.0--72.6\% of cases.

After blurring, Patho-R1 repeats its original text-only error on 279 of 397 \textbf{Image-Fixed} questions (70.3\%) and LLaVA-Med does so on 20 of 122 (16.4\%). Among flipped corrections, the exact text-only mistake accounts for 69.0--90.5\% of switches across models. To rule out a simple runner-up effect, we further restrict this check to switches where the text-only error ranked third or lower under the original image. Even in these cases, it regains first place in 55.4--82.2\% of switches across four models, and in one of nine switches in LLaVA-Med.

\noindent\textbf{Finding 3: Blurring fine tissue detail can cause the model to repeat its original text-only error.} Blurring disrupts Image-Fixed answers more often than Both-Correct answers in all five models. When a correction is lost, the model selects the exact wrong option it chose without the image in 69.0--90.5\% of cases.
\FloatBarrier

\section{Discussion and Conclusion}
\label{sec:discussion}

Our three-stage analysis shows that a pathology VLM can give the same answer with and without an image for different reasons. Blurring can narrow the margin of a shared correct answer even when the selected option stays the same. Fine-grained tissue detail can also overturn a text-only mistake, yet the preference elicited by the prompt can persist. Across all five models, text-only errors are repeated more often than corrected (50.6--74.2\% vs.\ 9.4--34.4\%). Among repeated errors with a text-only match, option-specific tokens recur at identical layers in 81.7--94.5\% of cases. When blurring disrupts a visual correction, the original text-only mistake returns in 69.0--90.5\% of cases. Together, these observations suggest that visual evidence can temporarily suppress a competing language prior.

\subsection{Recommendations for Pathology VLM Evaluation}
Because aggregate accuracy conflates genuine morphological recognition with text-only guessing, we recommend that future pathology VLM benchmarks adopt three diagnostic practices alongside standard accuracy.
\begin{enumerate}
    \item \textbf{Report paired text-only baselines and error correction rates.} For the same set of text-only mistakes, compare the fraction corrected by the image ($n_{\text{IF}}/N_{\text{err}}$) with the fraction repeated unchanged ($n_{\text{RE}}/N_{\text{err}}$).
    \item \textbf{Measure resilience to visual degradation via the blur-reversion rate.} Report how often visual corrections fail under controlled blurring. Among these failures, the blur-reversion rate measures how often the model returns to the original text-only error.
    \item \textbf{Disaggregate performance across benchmarks.} Reporting dataset-level breakdowns prevents small, curated cohorts (such as PathOPEN, which accounts for 4.5\% of our combined set) from being masked by larger benchmarks (Table~\ref{tab:accuracy_outcomes}a).
\end{enumerate}

\subsection{Implications for Model Design and Mitigation}
Our findings point to three directions for mitigating language shortcuts in pathology VLMs.
\begin{itemize}
    \item \textbf{Decoding-time debiasing.} Visual contrastive decoding~\cite{leng2024vcd} contrasts predictions from original and distorted images. In pathology, calibrating option logits against a text-only or blurred-image pass could reduce the influence of language priors without retraining.
    \item \textbf{Grounding reasoning models in visual evidence.} Patho-R1, trained with reinforcement learning for pathology reasoning~\cite{pathor12026}, achieves the largest accuracy gain from adding the image (+16.8 points) and is the only model showing a negative text-only readout gap on repeated errors. Yet it still repeats 50.6\% of its text-only mistakes and reverts to the original error in 88.3\% of corrections lost to blurring. Future training could anchor intermediate reasoning steps to specific tissue regions and test whether this reduces repeated errors.
    \item \textbf{Preserving high-resolution morphological detail.} The sensitivity of visual corrections to Gaussian blur motivates testing whether less aggressive visual token downsampling preserves fine morphological detail. Training on paired original and blurred patches could also help models distinguish answers that depend on that detail.
\end{itemize}

\subsection{Limitations and Conclusion}
This study has three main limitations. First, we focus on multiple-choice questions to cleanly define mutually exclusive option token sets. Models may already have compared the options before the final prompt position we probe. Extending this framework to open-ended pathology report generation remains an important next step. Second, our experiments evaluate single-field microscopy patches. In whole-slide images, aggregating evidence across fields may change how visual evidence interacts with language priors. Third, while our pooled evaluation spans 1,920 questions, individual dataset sizes are imbalanced.

In conclusion, pathology VLMs use fine-grained visual evidence, yet the preference elicited by language can survive a visual correction. The return of the same error when tissue detail is lost suggests that visual evidence can temporarily suppress this preference. Evaluating and training pathology VLMs should therefore reward models for reliably overturning language shortcuts when the tissue shows otherwise.

\paragraph{AI disclosure.}
The authors used AI writing tools and OpenAI Codex to draft, restructure and edit the manuscript, prepare figure code and check numerical results.

\end{document}